\documentclass{article} 
\usepackage{iclr2027_conference,times}

\usepackage{amsmath,amsfonts,bm}

\def\eqref#1{equation~\ref{#1}}

\def\1{\bm{1}}

\DeclareMathAlphabet{\mathsfit}{\encodingdefault}{\sfdefault}{m}{sl}
\SetMathAlphabet{\mathsfit}{bold}{\encodingdefault}{\sfdefault}{bx}{n}

\usepackage{hyperref}
\usepackage{url}
\usepackage{xurl}
\usepackage{enumitem}

\title{Transition Affinity: A Unified Notion of  \\ Geometry for LLMs and Text Corpora}

\author{Maxime Meyer\thanks{Equal Contribution}~~\thanks{IPAL, IRL2955, Singapore}\\
Department of Mathematics\\
National University of Singapore\\
\texttt{maxime.meyer@u.nus.edu} \\
\And
Zongmin Li$^*$\thanks{CNRS@CREATE LTD, Singapore}~~\thanks{Institute for Infocomm Research, A*STAR, Singapore} \\
College of Computing and Data Science\\
Nanyang Technological University \\
Singapore \\
\And
Yannis Montreuil$^*$$^\dagger$$^\ddagger$$^\S$    \\
School of Computing\\
National University of Singapore  \\
\And
Caroline Chaux$^\dagger$\\
Aix Marseille Univ, CNRS, I2M\\
Marseille, France \\
\And
Vincent Y. F. Tan    \\
Departments of Mathematics \& Electrical and Computer Engineering\\
National University of Singapore \\
}

\usepackage{mathtools}
\usepackage{algorithm}
\usepackage{algpseudocode}
 \usepackage{booktabs}
\usepackage{amsthm}
\usepackage{thmtools}
\usepackage{graphicx}
\usepackage{stmaryrd}
\usepackage{placeins}

\theoremstyle{definition}
\newtheorem{definition}{Definition}

\theoremstyle{remark}
\newtheorem{remark}{Remark}

\iclrfinalcopy 
\begin{document}

\maketitle

\begin{abstract}
  Transformer next-token predictions induce an argmax partition of the embedding space, where each cell consists of representations for which a given vocabulary token has maximal logit.
  We first argue that this representation is a useful way to interpret a transformer.
  We then show that the geometry of this partition is governed by a simple phenomenon: the size of the contact region between two cells is highly correlated to the probability of the two corresponding tokens following one another.
  This yields a common geometric representation, allowing us to compute correlations between two LLMs, two corpora, or an LLM and a corpus.
  Finally we conduct experiments on distillation detection to confirm the validity of the correlation metric, which we call transition affinity, and to highlight potential future applications.
\end{abstract}

\section{Introduction}

Transformers~\citep{Vaswani_A_2017_p-nips-OG}, driven by their success in natural language processing~\citep{wolf-etal-2020-transformers}, have become the dominant architecture in modern deep learning. They rely on mapping units of text, known as tokens, to a high dimensional space called the \emph{embedding space}. As such, this space is thought to carry meaningful structure about language and about the world it describes, and its characteristics have been an important object of study in the last years.
Indeed, the embedding spaces of LLMs have been shown to encode semantic concepts such as space, time, and truth along directions~\citep{gurnee2024language, park2024the, marks2024the, park2025the}, but also more complex features such as sarcasm, deception or incompetence~\citep{templeton2026scalingmonosemanticityextractinginterpretable}, and grammatical structure shared across languages~\citep{brinkmann-etal-2025-large}. In this work we take a more general approach. Rather than extracting specific meanings from the embedding space, we study how its geometry is shaped by the statistical features of the training data.

Our object of study is what we call the \emph{argmax partition} of the embedding space (Section~\ref{sec:argmax_partition}).
To sample the next token, a transformer maps a vector of its embedding space to a probability distribution over the vocabulary.
We can therefore partition the embedding space according to the most likely next token.
This leads to one cell per token, containing the vectors for which that token is the top prediction.
Seen through this partition, generation is a walk from cell to cell. The model reads a token, its embedding lands in some cell, it emits the token of that cell, and moves on.
Intuitively, a transformer should mostly hop between neighbouring cells, as illustrated in Section~\ref{sec:synthetic}.

Our analysis relies on the intuition that a hop is most likely to lead to closer cells.
This motivates our definition of the geometry of a transformer.
For any two tokens $\mathbf t_1,\mathbf t_2\in\mathcal V$ with cells $\mathcal C_1$ and $\mathcal C_2$, we can compute the proportion $\tau_{\mathbf t_1\rightarrow\mathbf t_2}$ of $\mathcal C_1$ that is closest with $\mathcal C_2$.
Accordingly, we define the geometry of a transformer $\mathcal T$ as the matrix $\mathcal G_{\mathcal T}=\big(\tau_{\mathbf t_1\rightarrow\mathbf t_2}\big)_{\mathbf t_1,\mathbf t_2\in\mathcal V}$. An equivalent geometry can easily be computed for any corpus of texts or document $\mathcal D$ as the matrix $\mathcal G_{\mathcal D}=\big(\pi_{\mathbf t_1\rightarrow\mathbf t_2}\big)_{\mathbf t_1,\mathbf t_2\in\mathcal V}$, where $\pi_{\mathbf t_1\rightarrow\mathbf t_2}$ denotes the probability that $\mathbf t_2$ follows $\mathbf t_1$. We call transition affinity the correlation between both geometries and show that it does indeed carry meaning in Section~\ref{sec:transition_affinity}.

Finally, as a test of validity, we use transition affinity to detect
distillation and fine-tuning between models (Section~\ref{sec:distillation}). We also analyse the evolution of transition affinity during training in Section~\ref{sec:training_analysis}.

\subsection{Related Work}

Transition affinity studies the bigram statistics of the transformer, that is the frequency and probability of pairs of adjacent items.
The intuition that those statistics are largely encoded in the embedding and unembedding matrices stems from~\citet{elhage2021mathematical}. More generally, studying the embedding space through the lens of these matrices has become standard in interpretability.
The logit lens~\citep{nostalgebraist2020logit} and the tuned
lens~\citep{belrose2023eliciting} use them to project intermediate representations onto the vocabulary, \citet{geva-etal-2022-transformer} and
\citet{dar-etal-2023-analyzing} to interpret weight matrices in vocabulary space,
and \citet{cancedda2024spectral} studies the spectrum of the unembedding
matrix and its degenerate directions.
These work motivate the argmax partition as a visual tool to represent how a transformer navigates its embedding space.

The structure of the embedding space of transformers has been extensively studied both empirically and theoretically. It has been shown to satisfy several characteristics, four of which we mention in the following. This paper adds transition affinity to the list. All four of those existing constraints are clearly compatible with the transition affinity constraint \footnote{We note that for the Linear Representation Hypothesis (LRH), the embedding dimension needs to be big enough to be able to encode both all LRH and transition affinity constraints.}.

\textbf{The Mixed-State Presentation.} The most closely related work to ours is that of \citet{shai2024transformers}, who also study how the structure of the training data influences that of the embedding space at the last layer. More specifically, they show that a transformer trained on data sampled from a Hidden Markov Model exhibits its mixed-state presentation as the embedding space. In contrast, we focus our analysis on much simpler concepts, which allows it to scale to bigger models. We discuss this relation further in Remark~\ref{rmk:msp}.

\textbf{The Linear Representation Hypothesis.} \citep{mikolov-etal-2013-linguistic, pennington-etal-2014-glove, nanda-etal-2023-emergent, park2024the, hollinsworth-etal-2024-language} show that semantic concepts are represented as vectors in the embedding space of  NLP models ({\it e.g.} "king - man + woman $\simeq$ queen"~\citep{NIPS2013_9aa42b31}). \citet{merullo2025linear} study the number of co-occurrences needed for such representations to form in the context of factual recall relations.

\textbf{The Manifold Hypothesis.} The hypothesis that only a lower dimensional submanifold of the embedding space is being used by a transformer has been discussed in the past years~\citep{robinson2025token}.

\textbf{On Anisotropy.} Other work has showed that
embeddings tend to occupy a narrow cone in high-dimensional space~\citep{mimno-thompson-2017-strange, mu2018all, gao2018representation, ethayarajh-2019-contextual, li-etal-2020-sentence, cai2021isotropy}. \citet{stollenwerk-stollenwerk-2025-better} show how Adam leads to more frequent tokens $i$ corresponding to larger zones $\mathcal C_i$ in the argmax partition.

Finally, another line of work relates embedding geometry to the co-occurrence
statistics of the training data. \citet{levy2014neural} prove that word2vec~\citep{word2vec},
at its optimum, sets the dot product of a word vector and a context vector to
the pointwise mutual information of the pair (how much more often two words
appear together than if they were unrelated) minus a constant.
\citet{yang2018breaking} discuss how the embedding dimension limits the
performance of models. \citet{zhao2024implicit} show that next-token training
drives the logits toward a matrix fixed by which tokens follow each context
and with what probability, so that contexts with the same set of possible
next tokens collapse onto a common subspace. We aim to produce a much more interpretable analysis.

\section{The Argmax Partition of a Transformer}
\label{sec:argmax_partition}

\begin{figure}[ht]
\centering
\includegraphics[width=\linewidth]{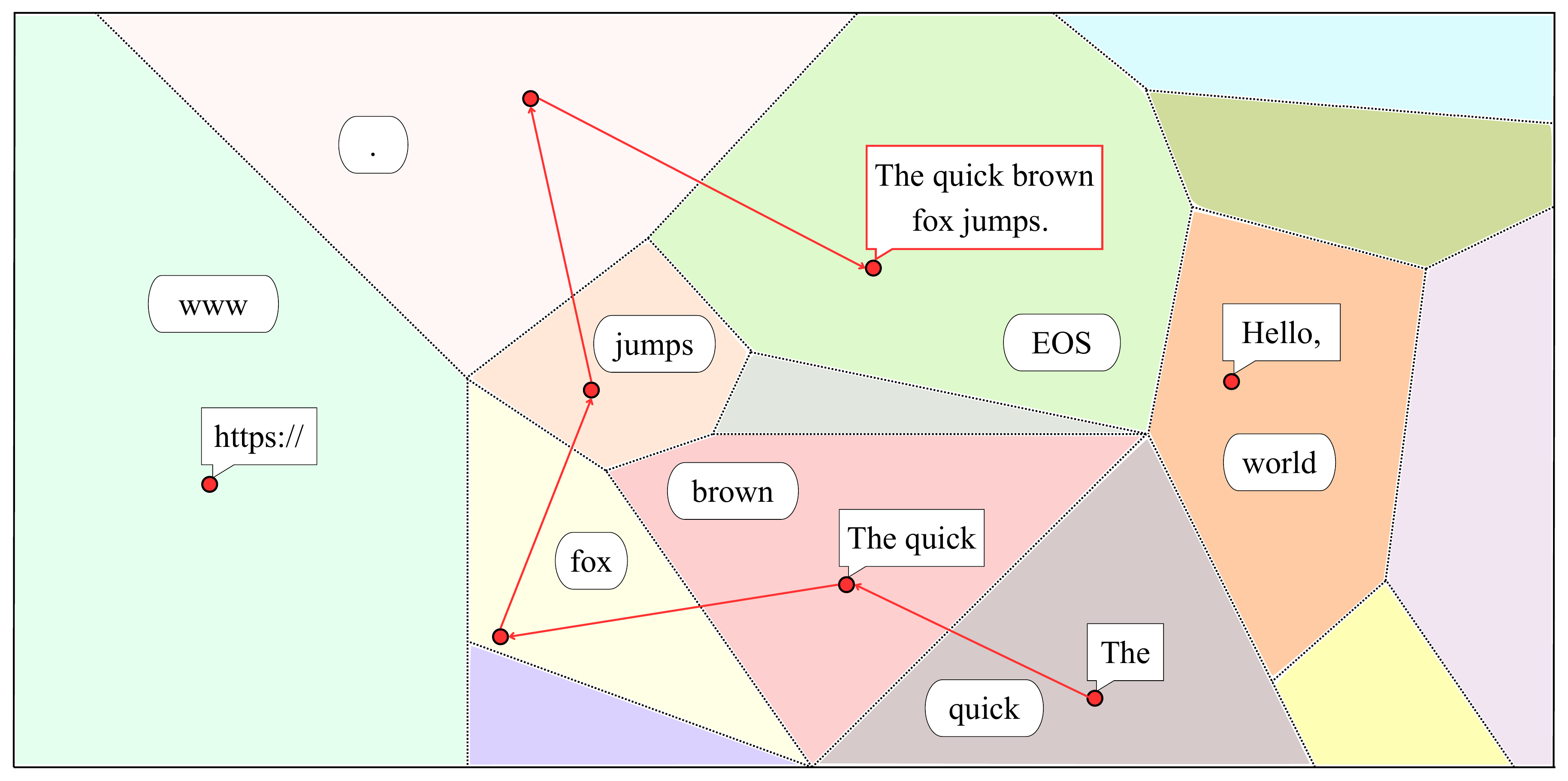}
\caption{\textbf{Plane cut of the argmax partition.} The transformer can be viewed as following trajectories in the argmax partition. Each successive final embedding is indicated by a red dot. The next word is sampled according to the position of that embedding, which leads to a new final embedding, {\it etc}.
Note that this figure is for illustration purposes and doesn't correspond to an actual transformer, as any trajectory of length greater than $2$ will almost surely not belong to a $2$-dimensional plane.
}
\label{fig:embed_space}
\end{figure}

We start by introducing the definition of a transformer, and the notations we will be using throughout the paper.

\begin{definition}[Transformer]
    Let $\mathcal V=\{\mathbf t_1\ldots,\mathbf t_{|\mathcal V|}\}$ be the vocabulary, that is the set of all possible tokens, and write $\{\mathbf e_1\ldots,\mathbf e_{|\mathcal V|}\}$ the associated vectors in the embedding space $\mathbb R^d$. A transformer of embedding dimension $d$ sends any sequence of arbitrary length $n$, $\mathbf t_{i_1}\ldots\mathbf t_{i_n}\in\mathcal V^n$, to a vector $\mathbf h\in\mathbb R^d$ (the hidden representation of the last token at the last layer). A logit $\ell_i(\mathbf h)=\langle \mathbf e_i,\mathbf h\rangle$ is then associated to each token $\mathbf t_i$. This is mapped to a probability distribution over $\mathcal V$ using $\mathrm{softmax}$, and the next token is sampled accordingly.
\end{definition}

We can now define the argmax partition that is our main object of study in this paper. This partition was introduced by~\citet{meyer2026how} who use it to justify the intuition behind their proofs.

\begin{definition}[Argmax partition]
    We partition the embedding space such that each cell consists of representations for which a given vocabulary token has maximal logit. Formally, the cell associated with token $i$ is
\[
    \mathcal C_i
    =
    \left\{
        \mathbf h\in\mathbb R^d:
        \ell_i(\mathbf h)\geq \ell_j(\mathbf h)
        \text{ for all }j\in[|\mathcal V|]
    \right\}.
\]
\end{definition}

We illustrate the argmax partition in Figure~\ref{fig:embed_space}. A few important geometric properties of the argmax cells are the following.

\begin{restatable}[Geometric characteristics of the argmax cells]{property}{propargmax}
\label{prop:cells_geometry}
    Clearly, every $\mathcal C_i$ corresponds to a convex cone with apex at the origin. This is illustrated in Figure~\ref{fig:synthetic-cycles-overview}. However, since the embedding dimension $d$ is typically greater than $2$, we represent the argmax partition by taking a plane cut of the embedding space throughout this paper (as illustrated in Figure~\ref{fig:embed_space}). The cells then correspond to convex polygons.
\end{restatable}

We prove this in Appendix~\ref{sapp:cells_geometry}.

\section{The Argmax Partition Preserves the structure of the training data}
\label{sec:synthetic}

In this section we give a simple illustration of the usefulness of the argmax partition. We show that for a transformer with tied embeddings trained on synthetic data sampled following a Markov chain, the argmax partition is exactly the same as the Markov graph.

\begin{definition}[Markov chain]\label{def:markov}
A (time-homogeneous) Markov chain on a finite state space $\mathcal V$ is specified by a transition
probability $\nu:\mathcal V\to\Delta(\mathcal V)$, where $\Delta(\mathcal V)$ denotes the simplex of
distributions on $\mathcal V$: from a state $\mathbf t$, the next state is sampled from $\nu(\mathbf t)$,
independently of the past. Its \emph{Markov graph} is the directed graph on $\mathcal V$ with one node
per state and an edge $\mathbf t\to\mathbf t'$ whenever $\nu(\mathbf t)$ puts positive mass on
$\mathbf t'$.
\end{definition}

\textbf{Generating the argmax partition}
The argmax partition can be generated exactly. If the last token at the last layer of the transformer has an embedding vector $\mathbf h$, the next token is sampled following the softmax of $(\ell_i(\mathbf h)=\langle \mathbf e_i,\mathbf h\rangle)_i$. Here, the $\mathbf e_i$ are simply the rows of the unembedding matrix. Whatever $\ell_i(\mathbf h)$ is greater corresponds to the most likely next token. We can compute those linear convex cells exactly to generate the argmax partition figures.

\textbf{Experimental setting.}
We generate synthetic data using Markov chains. We take the state space to be the vocabulary $\mathcal V$, so that each state is a token. The initial state $\mathbf t_{i_1}$ is sampled uniformly at random and every following token $\mathbf t_{i_{n+1}}$ is sampled from a distribution $\nu(\mathbf t_{i_n})$ depending only on $\mathbf t_{i_n}$.
For simplicity, we take $\nu(.)$ to be the uniform distribution on a subset of the vocabulary set\footnote{Except for the last chain, where $a$ is followed by $b$ with probability $0.9$ and by $g$ with probability $0.1$.}. A data set is then fully described by a directed graph, with one node for every token, and an arrow for every possible next token.
We train a transformer with one layer, one attention head, an MLP of width $8$, learned positional embeddings, and no normalization layers. The embedding dimension $d$ is between $2$ and $7$, depending on the experiment. Input and output embeddings are tied. Weights are initialized i.i.d. from\ $\mathcal N(0,0.2^2)$ and trained by plain SGD (learning rate $0.3$, batches of $64$ sequences of length $16$) on the next-token cross-entropy.

\begin{remark}[Related work]\footnote{Another line of work studying the training dynamics of transformers on Markov chains showed that transformers first learn unigram statistics, then bigram statistics, and that induction heads~\citep{olsson2022incontextlearninginductionheads} let models learn those from context~\citep{bietti2023birth, edelman2024the}. The loss landscape in such tasks was analyzed by \citet{makkuva2024local,makkuva2025attention}. These analyses were extended to $n$-grams by \citet{chen2024unveiling, NEURIPS2024_f8a20700, pmlr-v267-varre25a} and to more general causal graph structures by~\citet{nichani2024how}. We focus on embedding geometry instead, and show how the bigram statistics of the training data appear in the argmax partition of the embedding space.}
\label{rmk:msp}
    This view of the embedding space is closely related to the mixed-state presentation (MSP)
    of~\citet{shai2024transformers}. The difference is that we study Markov chains, where the emitted
    token is the state itself, instead of hidden Markov models, where a state $\mathbf s$ emits a token
    $\mathbf t\sim\nu_{\mathbf s}$ drawn from an emission distribution. While the MSP of a Markov chain is
    exactly its Markov graph, it is a much richer object for a general hidden Markov model. Indeed, some finite models have an infinite MSP. Their framework therefore is a generalization of ours, at the price of
    an analysis that stays tractable only at small scale. Indeed, \citet{shai2024transformers} study
    transformers with four attention heads in total on three-state hidden Markov models. In contrast, our simpler
    setting lets us measure the transition affinity of state-of-the-art transformers.
\end{remark}

\begin{figure}[ht]
\centering
\includegraphics[width=\linewidth]{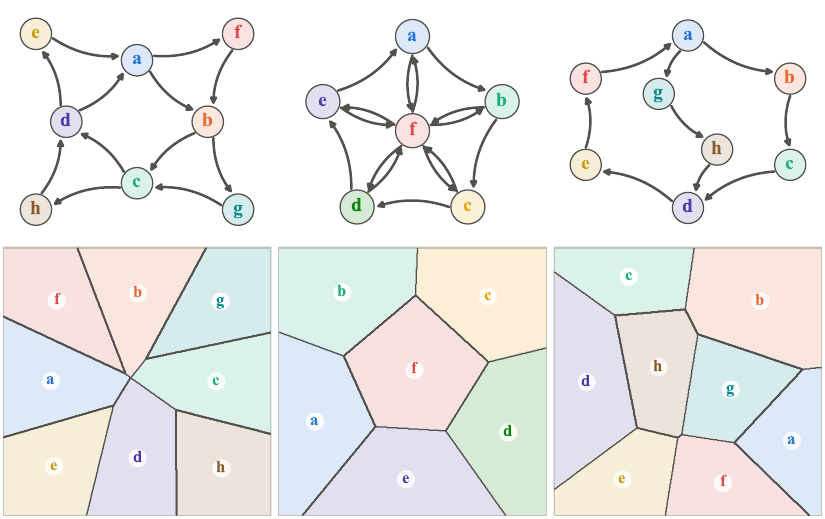}
\caption{\textbf{The argmax partition perfectly matches the Markov graph of the data is was trained on.} We train a transformer on three different Markov chains, represented on the \emph{top row}. We show a plane cut of the argmax partition of the trained transformer on the \emph{bottom row}. 
}
\label{fig:synthetic-noiseless}
\end{figure}

\subsection{Testing Different Markov Chains}
\label{sec:synthetic-noiseless}

\textbf{On the plane cut selection.} Since the argmax partition is in $d$ dimensions, we need to choose a plane cut to represent, which affects the interpretation. We tried to mitigate this issue by following an objective criterion for the choice of the plane: we pick the plane that maximizes the size of the smallest cell (we keep the best of forty thousand random planes, refined by hill-climbing). We expect such a plane to be the most representative, as all cells have close to equal surfaces. This objective criterion departs from previous work which specifically choose the plane that match their prediction the best~\citep{shai2024transformers}.

We show the planes of transformers of dimensions $d=4,3,7$ respectively in Figure~\ref{fig:synthetic-noiseless}. Each is trained for $4000$ steps, and every run ends within $0.024$ nats\footnote{Here, we compute the distance between two distributions $p$ and $q$
over a finite alphabet using KL divergence:
$D_{\mathrm{KL}}(p\,\|\,q)=\sum_i p_i\ln\tfrac{p_i}{q_i}$ nats.} of its respective Markov chain.

\subsection{Showing the Impact of Noise}
\label{sec:synthetic-cycles}

We now study a two-dimensional transformer, so that the argmax partition can be represented entirely. Note that by definition, every cell of the argmax partition is a cone with apex at the origin, so this is exactly what we observe in $2$ dimensions. We train a transformer for $900$ steps on the simple 6-cycle $a\to b\to c\to d\to e\to f\to a$, with added noise $\varepsilon$: the next token follows the cycle with probability $1-\varepsilon$, and is sampled uniformly over the other five tokens with probability $\varepsilon$.

\begin{figure}[ht]
\centering
\includegraphics[width=\linewidth]{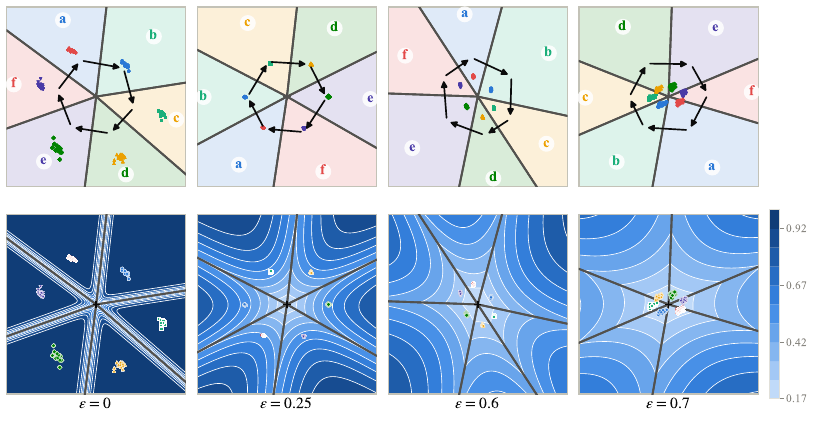}
\caption{\textbf{Argmax partition of a two-dimensional transformer on the 6-state ordered cycle Markov chain with increasing noise.}
\emph{Having a yellow point in the green zone means that for this instance, the last token was yellow (c), and the next predicted token was green (d).}
\textbf{Top:} the argmax cells, labeled by token. The dots are the final hidden states of the $16$-token sequences, colored by the token just read; the black arrows join the cones of consecutive tokens. \textbf{Bottom:} the largest predicted probability $\max_i p_\theta(i\mid h)$. \textbf{Main observation:} the cones sit in the order of the cycle. The state after token $i$ lies in the cone of $i+1$, with it becoming closer to $0$ (and hence less confident) as the noise increases.}
\label{fig:synthetic-cycles-overview}
\end{figure}

Figure~\ref{fig:synthetic-cycles-overview} shows the outcome for four different seeds with $\varepsilon\in\{0,0.25,0.60,0.70\}$. The first thing we notice is that no matter the initialisation, the final argmax partition follows the Markov graph. Remarkably, this holds even for $\varepsilon=0.7$, where the cycle is barely a preference: the successor has probability $0.3$, and each other token $0.14$. Second, as the noise increases, the representations become closer to the origin. Indeed, if the representation lies at the origin, the next token is sampled totally uniformly. So the closer the representation is to the origin, the less it matters which cell it lies in.

\section{Transition Affinity}
\label{sec:transition_affinity}

The intuition we have established so far is to see a transformer as doing small steps in the argmax partition (as shown in Figure~\ref{fig:embed_space}). It hops from cell to cell, where every successive cell corresponds to the most likely predicted token. Intuitively, if the hops are small, the transformer should only hop to neighbour cells. If we push this idea even further, which cell is closest should be correlated to which token comes next.

To formalise this, we define two different geometries:
\begin{itemize}
    \item For models, the contact region between cell $i$ and cell $j$ is the portion $\tau_{\mathbf t_i\rightarrow\mathbf t_j}$ of cell $i$ that is closest to cell $j$, as shown in Figure~\ref{fig:markov-ta}. The model geometry is then simply the set of all contact regions $(\tau_{\mathbf t_i\rightarrow\mathbf t_j})_{i,j}$. This is equivalent to studying a \textbf{second-order argmax partition}.
    \item For text corpora, the geometry is simply the empirical probability $\pi_{\mathbf t_i\rightarrow\mathbf t_j}$ of one token following another.
\end{itemize}

We define transition affinity as the correlation between any two geometries (Section~\ref{ssec:ta-def}).
Clearly, $ \tau_{\mathbf t_i\rightarrow\mathbf t_j}$ is nonzero exactly for the tokens that correspond to adjacent cells in the argmax partition and we show in Appendix~\ref{app:markov} how transition affinity applies to the setting of Figure~\ref{fig:synthetic-noiseless}.
We show that it is high between language models and English Wikipedia in Section~\ref{ssec:ta-validation}. Section~\ref{ssec:ta-simpler-explanations} checks that it captures more than token frequency and cosine similarity. Section~\ref{sec:training_data} shows that it reflects the corpus a model was trained on.


\subsection{Definition of Transition Affinity}\label{ssec:ta-def}

For a model $M$, we define its geometry as the relative sizes of contact regions inside each argmax cell. Within $\mathcal C_i$, token $i$ has the largest logit; the runner-up token labels a further subdivision of that cell. These yield a second order argmax partition, where we are looking at the two most likely next tokens instead of one. To measure these regions, we sample vectors from the embedding space following a Gaussian as detailed in Appendix~\ref{sapp:ta_law}. We evaluate the logits over the full vocabulary, and let $a(\mathbf h)$ and $b(\mathbf h)$ index the largest and second-largest logits, respectively, with a fixed rule for ties. For $i\ne j$, define
\begin{equation}
 n_{ij}=\sum_{r=1}^{N}\mathbf 1\{a(\mathbf h_r)=i,\ b(\mathbf h_r)=j\},\qquad
 n_i=\sum_{j\ne i}n_{ij},\qquad
 \widehat\tau_{\mathbf t_i\rightarrow\mathbf t_j}^{M}=\frac{n_{ij}}{n_i}\quad(n_i>0).
 \label{eq:probe_affinity}
\end{equation}
Normalizing by $n_i$ compares runner-up identities within the same cell. The ratio estimates $\Pr[b(\mathbf h)=j\mid a(\mathbf h)=i]$. We use this fraction as the model geometry $(\tau_{\mathbf t_i\rightarrow\mathbf t_j})$. 

Similarly we can define an equivalent notion of geometry for any corpus $\mathcal D$. Let $c^{\mathcal D}_{ij}$ count adjacent occurrences of $\mathbf t_i\mathbf t_j$ within an article, and define the corpus geometry $(\pi_{\mathbf t_i\rightarrow\mathbf t_j})$ as
\begin{equation}
 c^{\mathcal D}_i=\sum_k c^{\mathcal D}_{ik},\qquad
 \widehat\pi_{\mathbf t_i\rightarrow\mathbf t_j}^{\mathcal D}=\frac{c^{\mathcal D}_{ij}}{c^{\mathcal D}_i}\quad(c^{\mathcal D}_i>0).
 \label{eq:corpus_affinity}
\end{equation}
Thus $\widehat\pi_{\mathbf t_i\rightarrow\mathbf t_j}^{\mathcal D}$ is the empirical probability of $\mathbf t_j$ occurring immediately after $\mathbf t_i$. Every adjacent pair is counted, so three consecutive tokens contribute two bigrams. 

\textbf{Transition Affinity.}
We define transition affinity as the correlation between both geometries. We restrict the analysis to the set $\mathcal P^+_{\mathcal T,\mathcal D}$ of pairs observed in both geometry and text,
\begin{equation}
 \mathcal P^+_{\mathcal T,\mathcal D}
 =\{(i,j):i\ne j,\ n_{ij}>0,\ c^{\mathcal D}_{ij}>0\}.
 \label{eq:positive_overlap_pairs}
\end{equation}
For a pair set $\mathcal P$ on which both geometries are defined, transition affinity is the Spearman correlation,
\begin{equation}
 \rho_s(\mathcal P)=\operatorname{Corr}_{(i,j)\in\mathcal P}\!\left(
 \operatorname{rank}_{\mathcal P}(\widehat\tau_{\mathbf t_i\rightarrow\mathbf t_j}^{M}),
 \operatorname{rank}_{\mathcal P}(\widehat\pi_{\mathbf t_i\rightarrow\mathbf t_j}^{\mathcal D})\right),
 \label{eq:rank_affinity}
\end{equation}
where $\mathrm{Corr}$ is the Pearson correlation and $\operatorname{rank}_{\mathcal{P}}(\cdot)$ is the position of a pair when all pairs in $\mathcal{P}$ are sorted by increasing value, with ties assigned their average position. That is $\rho_s(\mathcal P)=1$ if all pairs are ranked the same.


\subsection{Validation of Transition Affinity}\label{ssec:ta-validation}

If the size of the contact regions is indeed correlated with the probability of one token following another, we should observe a high transition affinity between a model and a corpus representative of its training distribution. This is what we validate in the following.

\begin{figure}[ht]
\centering
\includegraphics[width=\linewidth]{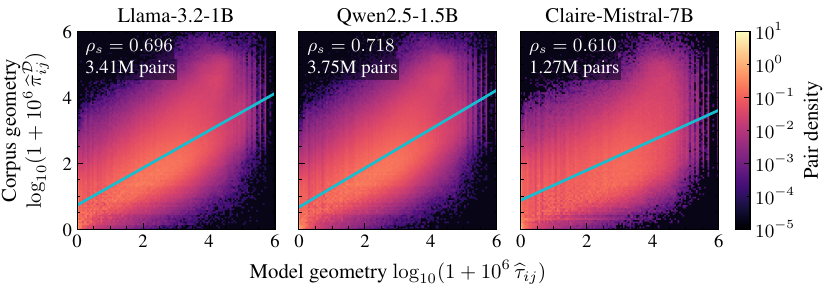}
\caption{\textbf{Both geometries align.} Conditional bigram frequency against the model geometry (sampled from $\mathcal N(\boldsymbol\mu,\Sigma)$ as detailed in Appendix~\ref{sapp:ta_law}).
Cyan lines are affine least-squares guides.
}
\label{fig:english_corpus_affinity}
\end{figure}

We use a deterministic subset of the 2023-11-01 English Wikipedia snapshot.\footnote{\href{https://huggingface.co/datasets/wikimedia/wikipedia}{Wikimedia/Wikipedia}, configuration \texttt{20231101.en}. The subset contains 1,181,146 distinct articles, including 945,025 measurement articles: 675.1M, 710.8M, and 801.2M tokens under the respective tokenizers.} The measurement articles are identical for Llama-3.2-1B~\citep{llama}, Qwen2.5-1.5B \citep{yang2024qwen2}, and Claire-Mistral-7B-0.1 \citep{jiang2023mistral}, and are tokenized separately for each model.\footnote{Model cards: \href{https://huggingface.co/meta-llama/Llama-3.2-1B}{Llama-3.2-1B}, \href{https://huggingface.co/Qwen/Qwen2.5-1.5B}{Qwen2.5-1.5B}, and \href{https://huggingface.co/OpenLLM-France/Claire-Mistral-7B-0.1}{Claire-Mistral-7B-0.1}.} We count adjacent tokens within articles, without adding special tokens or transitions across article boundaries. For each model, $N=10^9$ samples estimate $\widehat\tau^{M}$.
Across 3.41M, 3.75M, and 1.27M directed pairs, the observed correlations are $0.696$, $0.718$, and $0.610$ for Llama, Qwen, and Claire, respectively (Figure~\ref{fig:english_corpus_affinity}). That is in each model, pairs that receive larger geometric scores $\tau_{\mathbf t_i\rightarrow\mathbf t_j}$ also tend to have larger conditional bigram frequencies $\pi_{\mathbf t_i\rightarrow\mathbf t_j}$.

\textbf{Random-label control.}
Random relabeling gives mean correlations of $-0.011$, $-0.017$, and $-0.005$, respectively. The largest values among the 199 random assignments are $0.405$, $0.363$, and $0.200$, all below the corresponding observed correlations. We provide details in Appendix~\ref{sapp:ta_random}.

\subsection{Separating Transition Affinity from Simpler Explanations}
\label{ssec:ta-simpler-explanations}

We conduct additional tests to check that transition affinity captures more information than simpler measures in Appendix~\ref{app:ta}. First, the model and the corpus still agree when we only compare tokens of similar frequency (Appendix~\ref{sapp:ta_pairs}). Second, $\widehat\tau^{M}$ carries information on the corpus that the cosine similarity between output embeddings misses, whether or not input and output embeddings are tied (Appendix~\ref{sapp:ta_tied}).

\subsection{Transition Affinity Increases Through Training}
\label{sec:training_data}

\begin{figure}[ht]
\centering
\includegraphics[width=0.65\linewidth]{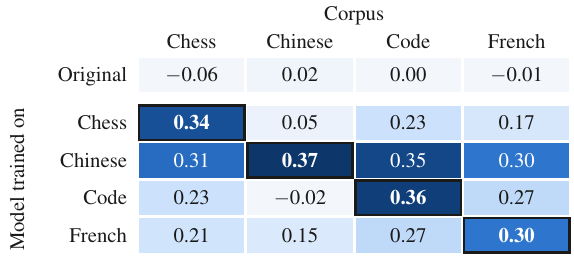}
\caption{\textbf{Each model's argmax partition is most correlated with the dataset it was trained on.}
Transition affinity between each model (rows) and the different datasets (columns).
For all four pre-trained models the diagonal entry is the largest of its row, while the off-diagonal entries stay closer to the values of the untrained model.}
\label{fig:correlation_pairwise}
\end{figure}

To obtain models whose embedding spaces reflect different training distributions, we pre-train the same architecture independently on datasets from four domains: Chess\footnote{https://huggingface.co/datasets/bingbangboom/chess-puzzles-images-large}, Chinese (CN)\footnote{https://huggingface.co/datasets/0xDing/wikipedia-cn-20230720-filtered}, Code\footnote{We use the R-language subset of https://huggingface.co/datasets/bigcode/the-stack}, and French (FR)\footnote{\texttt{gallica\_presse\_1.parquet} from https://huggingface.co/datasets/PleIAs/French-PD-Newspapers}.
All runs start from the same randomly initialized checkpoint of OLMo-2-0425-1B\footnote{https://huggingface.co/allenai/OLMo-2-0425-1B/tree/stage1-step0-tokens0B}, so that differences between the resulting models can be attributed to the data rather than to the initialization.
Each dataset is split 80:20 into training and validation sets, each model is trained for up to 10 epochs on its training split, and we keep the checkpoint with the lowest validation loss.
This yields four models, \(M_{\text{Chess}}\), \(M_{\text{CN}}\), \(M_{\text{Code}}\), and \(M_{\text{FR}}\), together with the untrained checkpoint \(M_{\text{Original}}\), which serves as a reference.

We then compute the transition affinity between every model \(M_i\) and the different datasets \(D_j\).
The result is the matrix of Figure~\ref{fig:correlation_pairwise}: one row per model, including the reference, and one column per dataset.
For the four pre-trained models, the diagonal entries compare a model with its own pre-training data and the off-diagonal entries compare it with the other three datasets.
If transition affinity records what the model learned during pre-training, the diagonal entry of each row should rise well above its value in the Original row, and should exceed the off-diagonal entries of the same row.

The off-diagonal entries also rise above the Original row, though by less than the diagonal.
This is expected: the four corpora are tokenized with the same vocabulary and share a large part of their bigram structure, such as the transitions involving punctuation, digits, whitespace, and subword continuations, and the datasets themselves are correlated with each other.
A model that learns the transitions of its own corpus therefore also learns the transitions common to all four, which raises its correlation with every dataset.
The diagonal measures the shared part plus the corpus-specific part, which is why it is the largest entry of each row. We confirm this phenomenon in the next Section, where we show that removing the most frequent tokens allows transition affinity to be more precise.

\begin{remark}[On why Chinese behaves differently in Figure~\ref{fig:correlation_pairwise}.]
The model trained on Chinese in Figure~\ref{fig:correlation_pairwise} exhibits similar correlations across all datasets.
The explanation is simply that since the set of tokens used by both models have an almost empty intersection, transition affinity doesn't work very well. Tokens such as punctuation marks dominate the metric and make it lose precision. We mitigated this in Appendix~\ref{app:distillation} by removing the top 20 most frequent tokens.
\end{remark}

\section{Using transition affinity to detect Distillation}
\label{sec:distillation}

Section~\ref{sec:transition_affinity} shows that transition affinity captures information about a model's training distribution. We now ask whether it also identifies relationships between models: whether models connected through distillation or subsequent adaptation correlate more strongly than models from other families. While dedicated detection methods may perform better, these results further confirm that transition affinity carries meaningful information about a model.We conduct further experiments in Appendix~\ref{app:distillation}.

\textbf{Experimental setting.} We use MiniLLM/teacher-gpt2-1.5B~\citep{gu2026minillmonpolicydistillationlarge} as the reference model: GPT-2 XL~\citep{radford2019language} fine-tuned on the databricks-dolly-15k instruction dataset\footnote{https://huggingface.co/datasets/databricks/databricks-dolly-15k}. We compare it with the four models in Table~\ref{tab:gpt}. The three MiniLLM students~\citep{gu2026minillmonpolicydistillationlarge} are fine-tuned from gpt2~\citep{radford2019language}, and two of them use the reference model as their teacher. As in Section~\ref{sec:transition_affinity}, we compute transition affinity over directed token pairs observed in both models. We report two settings: all eligible tokens, and excluding the 20 most frequent tokens (whitespace, commas, periods, newlines, and similar). We compare with four unrelated models sharing the exact same architecture. Full details are given in Table~\ref{tab:gpt-full}.
\begin{table}[ht]
    \centering
    \small
    \setlength{\tabcolsep}{5pt}
    \caption{\textbf{The transition affinity between MiniLLM/teacher-gpt2-1.5B and 4 models of increasing relatedness does increase as expected.} The unrelated models have the lowest correlation, and the GPT-2 models increase in correlation with how much of the backbone model they learn from: gpt2 shares only its training data, init-gpt2-120M adds the same fine-tuning data, SeqKD-gpt2-120M trains on the backbone model's generated tokens, and KD-gpt2-120M trains on its full next-token distributions. We report the mean for the unrelated models.}
    \label{tab:gpt}
    \begin{tabular}{@{}l l c l c c@{}}
        \toprule
        & \multicolumn{3}{c}{Fine-tuning on Dolly} & \multicolumn{2}{c}{Transition affinity} \\
        \cmidrule(lr){2-4} \cmidrule(l){5-6}
        Model & Initialization & Epochs & Target & All tokens & \textbf{Excl.\ top-20} \\
        \midrule
        other unrelated models       & --   & -- & --                            & 0.41 & \textbf{0.38} \\
        gpt2                    & --   & -- & --                            & 0.52 & \textbf{0.49} \\
        MiniLLM/init-gpt2-120M  & gpt2 & 3  & Human tokens                  & 0.55 & \textbf{0.53} \\
        MiniLLM/SeqKD-gpt2-120M & gpt2 & 20 & Teacher tokens                & 0.58 & \textbf{0.56} \\
        MiniLLM/KD-gpt2-120M    & gpt2 & 20 & Teacher logits & 0.63 & \textbf{0.61} \\
        \bottomrule
    \end{tabular}
\end{table}

\textbf{Related work.} \citet{pmlr-v267-zhu25a} test whether two models derive from one another using their weights, but requires both to share the same architecture. \citet{NEURIPS2025_30e55dfb} test from model outputs whether a model is derived from another. \citet{rawat2026referencebaseddistillationdetectionllms} identify the teacher of a distilled model among several candidates, but require access to an earlier training checkpoint of the model under test. Closest to our approach, \citet{finlayson2024logits, pmlr-v235-carlini24a} show that the output layer carries a model’s signature and can be recovered from API access alone. Transition affinity is a geometric approach which doesn't require the architectures to be identical, uses only the unembedding matrix, and needs no inference.

\section{Analysis of transition affinity during training}
\label{sec:training_analysis}

\begin{figure}[ht]
\centering
\includegraphics[width=0.65\linewidth]{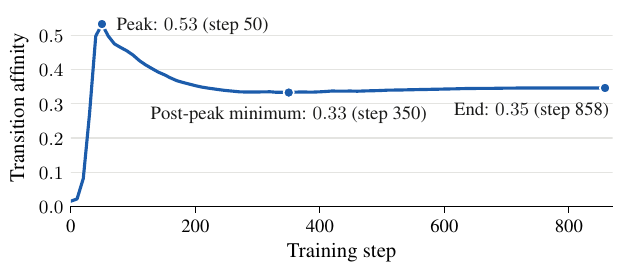}
\caption{Evolution of transition affinity during a single-pass pre-training on Wiki-CN.
}
\label{fig:correalation_checkpoint_olmo2}
\end{figure}

To examine how transition affinity evolves as the model is progressively exposed to training data, we start from the OLMo-2-0425-1B stage1-step0-tokens0B checkpoint and pre-train the model on Wiki-CN\footnote{https://huggingface.co/datasets/0xDing/wikipedia-cn-20230720-filtered} for a single epoch.
We study the behavior of transition affinity under a single-pass setting, where each example is used for training only once.
As shown in Figure~\ref{fig:correalation_checkpoint_olmo2}, transition affinity increases rapidly during the early stage of training, followed by a gradual decline. After reaching a post-peak minimum around step 350, it remains relatively stable for the remainder of the epoch. This is in line with prior work showing that language models first match bigram statistics before moving away from them~\citep{10.1162/tacl_a_00444, chang-etal-2024-characterizing, belrose2024neuralnetworkslearnstatistics}.

\section{Conclusion}
\label{sec:conclusion}

We introduced the argmax partition, a division of the embedding space into one convex cone per token of the unembedding matrix, and showed that it carries meaningful information about the structure of the training data. We then introduced transition affinity as a tool to extract bigram statistics from it. We showed that transition affinity has the potential to identify the training corpus of a model when the candidate corpora are varied enough, and to detect distillation and fine-tuning between models. 

\textbf{Limitations.}
The signal is noisy, because contact region sizes are shaped by constraints other than bigram statistics. In the embedding space, token frequency and confusability indirectly change the size of the contact regions. Indeed, frequent tokens have large cells that touch many others, and confusable tokens must sit close together, which enlarges their contact region whatever the corpus. Finally, transition affinity only considers bigram statistics. A more refined tool could take more characteristics of the partition into account, such as its cell sizes, its distances to the origin, or the paths through several cells that a generation follows.

\textbf{Future Work.}
Despite the noise described in the previous paragraph and only leveraging the unembedding matrix, a tool as simple as transition affinity detects relevant correlations, such as information about the training corpus and the lineage of a model. We find this promising, and we believe the tool is worth investigating further, both by correcting for the biases above and by extending it beyond bigram statistics. More broadly, we have suggested the argmax partition as a relevant object for studying transformers.

\section*{AI use statement}

In this work, we used generative AI tools for checking typos, writing proofs in latex, and helping with writing code.
We have not used generative AI tools to generate synthetic data sets, help develop theoretical models or conceptual frameworks, formulate mathematical claims, propose or refine hypotheses, design or provide feedback on research  methodology or experiments, assist with translation, clean and reformat dataset, support qualitative and thematic data analysis, interpret results.
Additionally, we used generative AI tools to create or modify scientific figures or images, create or edit software code, summarize or analyse existing literature, brainstorming, sourcing/searching for information, identify relevant literature. We have reviewed all AI-assisted work. LLM-generated code was verified and tested for correctness. We take responsibility for the final content of this work,
including text, claims or artifacts produced with the aid of generative AI.

\section*{Acknowledgements}

This research/project is supported by the National Research Foundation, Singapore under its AI Singapore Programme (AISG Award No: AISG3-PhD-2026-01-068T). 
V.~Y.~F.~Tan is supported by a Singapore National Research Foundation Investigatorship \mbox{(NRF-NRFI11-2026-0005)} and a  Singapore Ministry of Education AcRF Tier~2 grant \mbox{(A-8004062-00-00)}.
We thank Kelin Xia for many helpful discussions, which initiated the line of investigation pursued in this paper.
Finally, we thank Tan Minh Nguyen for suggesting to test transition affinity to detect distillation.

\bibliography{references}
\bibliographystyle{iclr2027_conference}

\appendix

\newpage

\section{Relationship between transition affinity and argmax partition}
\label{app:markov}

\begin{figure}[ht]
    \centering
    \includegraphics[width=0.9\linewidth]{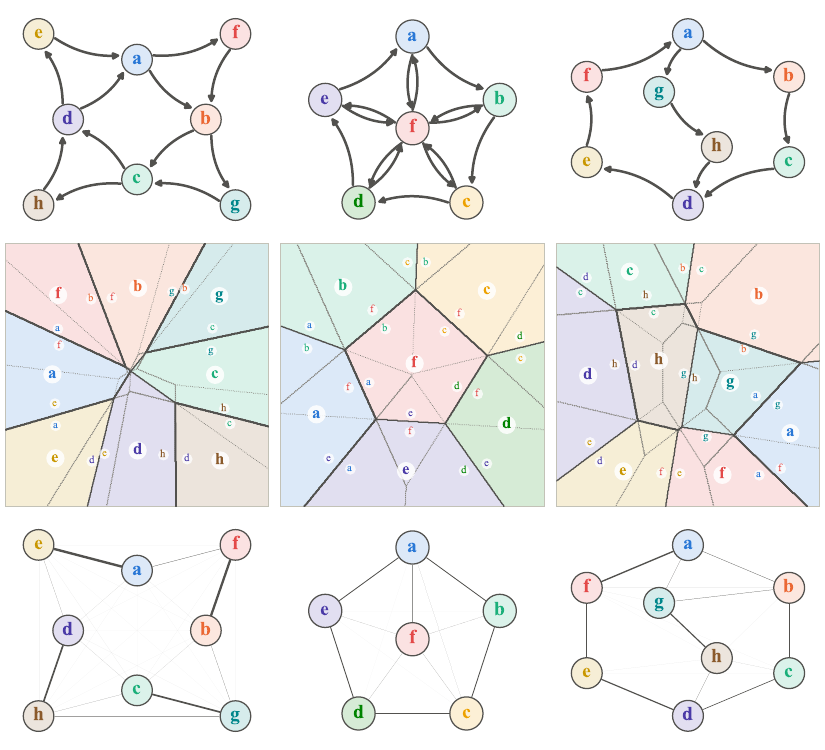}
    \caption{\textbf{The size of the contact regions recovers the Markov graph.}
\emph{Top row:} the three Markov chains of Figure~\ref{fig:synthetic-noiseless}.
\emph{Middle row:} a plane cut of the argmax partition of the trained transformer, each cell being labeled by its token in large letters. Inside each cell, dotted lines separate the contact regions, and a small letter gives the cell that each region is in contact with. Regions covering less than $1\%$ of the panel are left unlabeled.
\emph{Bottom row:} the graph read from the contact regions. The line between tokens $i$ and $j$ is wider and darker when the contact regions between their cells are larger, and two tokens are not joined when their cells have no contact region. The thick lines match the edges of the top row.}
    \label{fig:markov-ta}
\end{figure}

We plot in Figure~\ref{fig:markov-ta} the equivalent of Figure~\ref{fig:synthetic-noiseless} with the contact regions explicitly shown. Additionally, we show that the size of the contact regions corresponds to the Markov graph.
Inside the cell of every token $i$, dotted lines separate the contact regions. The contact region with cell $j$ is the part of cell $i$ on which $j$ has the second largest logit. It lies along the border between both cells, and it has positive volume exactly when the two cells share a border.
We measure the size of every contact region as a proportion of its cell, which is the quantity $\widehat\tau^{M}_{t_i\to t_j}$ of Equation~\ref{eq:probe_affinity}, by sampling points with uniformly distributed directions. On the bottom row, we then draw a line between tokens $i$ and $j$ whose width grows with the mean size of their two contact regions.
The thick lines reproduce the edges of the Markov graph of the top row. Over ten seeds, $87\%$, $100\%$ and $86\%$ of the total size of the contact regions falls on pairs of tokens that follow one another in the chain. If all contact regions had the same size, these shares would be $43\%$, $67\%$ and $32\%$.
In this setting the contact regions of cell $i$ with cell $j$ and of cell $j$ with cell $i$ have very similar sizes, so the bottom row leaves out the direction of the arrows.

\section{Proof of Property~\ref{prop:cells_geometry}}
\label{sapp:cells_geometry}

We prove the following.

\propargmax*

That is every cell $\mathcal C_i$ of the argmax partition is a convex polyhedral cone with apex at the origin.
Consequently, the intersection of $\mathcal C_i$ with any affine plane is a convex polygon.

\begin{proof}
\textbf{The cells are cones.} Since the logits are linear, for any $\mathbf h\in\mathbb R^d$,
\[
    \ell_i(\mathbf h)\ \ge\ \ell_j(\mathbf h)
    \iff
    \langle \mathbf e_i-\mathbf e_j,\ \mathbf h\rangle\ \ge\ 0 ,
\]
so that
\[
    \mathcal C_i \;=\; \bigcap_{j\neq i} H_{ij},
    \qquad
    H_{ij}:=\bigl\{\mathbf h\in\mathbb R^d:\ \langle \mathbf e_i-\mathbf e_j,\ \mathbf h\rangle\ge0\bigr\}.
\]
Each $H_{ij}$ is a closed half-space whose bounding hyperplane passes through the origin. In
particular $H_{ij}$ is convex, contains $\mathbf 0$, and is stable under multiplication by any
$\lambda\ge0$, since $\langle \mathbf e_i-\mathbf e_j,\lambda\mathbf h\rangle
=\lambda\langle \mathbf e_i-\mathbf e_j,\mathbf h\rangle$. These three properties are preserved by
intersection, so $\mathcal C_i$ is a convex cone with apex at the origin; it is polyhedral because it
is cut out by the finitely many ($|\mathcal V|-1$) linear inequalities above.

\textbf{Plane cuts are polygons.} Let $A=\mathbf h_0+\operatorname{span}(\mathbf u_1,\mathbf u_2)$ be
an affine plane and parametrise it by $\mathbf s\in\mathbb R^2\mapsto \mathbf h_0+U\mathbf s$, where
$U=[\,\mathbf u_1\ \mathbf u_2\,]$. Reading the inequalities above in this parametrisation,
\[
    \mathbf h_0+U\mathbf s\in\mathcal C_i
    \iff
    \bigl\langle\, U^{\top}(\mathbf e_i-\mathbf e_j),\ \mathbf s \,\bigr\rangle
    \ \ge\ \bigl\langle\, \mathbf e_j-\mathbf e_i,\ \mathbf h_0 \,\bigr\rangle
    \qquad\text{for all } j\neq i .
\]
Each of these is a closed half-plane of $\mathbb R^2$ (or, in the degenerate case
$U^{\top}(\mathbf e_i-\mathbf e_j)=\mathbf 0$, the empty set or all of $\mathbb R^2$). Hence
$\mathcal C_i\cap A$ is a finite intersection of half-planes, i.e.\ a convex polygon.
\end{proof}

\section{Additional Results on Transition Affinity}
\label{app:ta}

This appendix complements Section~\ref{sec:transition_affinity}. Unless stated otherwise, all results use $N=10^9$ samples, and are given in the order Llama-3.2-1B (tied embeddings) / Qwen2.5-1.5B (tied) / Claire-Mistral-7B-0.1 (untied).


\subsection{Sampling law}
\label{sapp:ta_law}

Throughout our paper, we use two distinct sampling methods, both leading to the same results. The first is to draw $N$ independent vectors $\mathbf h\sim\mathcal N(\boldsymbol\mu,\Sigma)$, where $\boldsymbol\mu$ and $\Sigma$ are the mean and covariance of the hidden representations $\mathbf h$ of the model on held-out text. More precisely, we compute $\boldsymbol\mu$ and $\Sigma$ on the final hidden representations of 4M tokens of English Wikipedia articles all different from the measurement articles. The second is to sample from a uniform box as in~\citet{meyer2026how}.

\begin{table}[ht]
\centering
\small
\caption{\textbf{Both sampling laws lead to the same conclusions.}}
\label{tab:ta_laws}
\begin{tabular}{lccc}
\toprule
 & Llama & Qwen & Claire \\
\midrule
Pairs in $\mathcal P^+_{\mathcal T,\mathcal D}$, $\mathcal N(\boldsymbol\mu,\Sigma)$ & 3.41M & 3.75M & 1.27M \\
Pairs in $\mathcal P^+_{\mathcal T,\mathcal D}$, box & 3.12M & 5.03M & 3.18M \\
\midrule
Transition affinity, $\mathcal N(\boldsymbol\mu,\Sigma)$ & 0.696 & 0.718 & 0.610 \\
Transition affinity, box & 0.704 & 0.677 & 0.623 \\
\bottomrule
\end{tabular}
\end{table}


\textbf{The box.} One can also sample $\mathbf h$ uniformly in a box $B=\prod_{k=1}^d[L_k,U_k]$. For Llama, we used the box of~\citet{meyer2026how}: following them, we sample points in the embedding space using both random and natural language sentences, update the boundaries as the smallest rectangle containing all embeddings, and stop once it stabilizes. For Qwen and Claire, $L_k$ and $U_k$ are the coordinate-wise minimum and maximum of the hidden representations on 786k tokens of held-out Wikipedia (262k each in English, French and Chinese).

We show in Table~\ref{tab:ta_laws} that transition affinity stays similar for both sampling laws.



\subsection{Random-label control}
\label{sapp:ta_random}

We check that transition affinity goes to $0$ if the tokens are relabeled randomly. We keep the model geometry $\widehat\tau^{M}$ unchanged, and relabel the corpus geometry according to a permutation $\sigma$. That is we replace tokens $i$ and $j$ by $\sigma(i)$ and $\sigma(j)$:
\begin{equation}
 \widehat\pi^{\mathcal D,\sigma}_{\mathbf t_i\rightarrow\mathbf t_j}
 =\widehat\pi^{\mathcal D}_{\mathbf t_{\sigma(i)}\rightarrow\mathbf t_{\sigma(j)}}.
 \label{eq:random_label_affinity}
\end{equation}
The score of the pair $(i,j)$ in the model is thus compared with the bigram probability of an unrelated pair $(\sigma(i),\sigma(j))$. We then compute the transition affinity between $\widehat\tau^{M}$ and $\widehat\pi^{\mathcal D,\sigma}$ as in Eq.~(\ref{eq:rank_affinity}), on the pairs $(i,j)$ for which both are positive. We repeat this for 199 permutations under each sampling law (Table~\ref{tab:ta_random}).

\begin{table}[ht]
\centering
\small
\caption{\textbf{No random relabeling reaches the observed transition affinity.} Transition affinity with the true labels, and its mean and maximum over 199 random permutations.}
\label{tab:ta_random}
\begin{tabular}{llccc}
\toprule
 & & Llama & Qwen & Claire \\
\midrule
Gaussian & True labels & 0.696 & 0.718 & 0.610 \\
 & Random, mean & $-0.011$ & $-0.017$ & $-0.005$ \\
 & Random, maximum & 0.405 & 0.363 & 0.200 \\
\midrule
Box & True labels & 0.704 & 0.677 & 0.623 \\
 & Random, mean & $-0.012$ & $-0.001$ & $-0.002$ \\
 & Random, maximum & 0.532 & 0.249 & 0.107 \\
\bottomrule
\end{tabular}
\end{table}

\begin{figure}[ht]
\centering
\includegraphics[width=.9\linewidth]{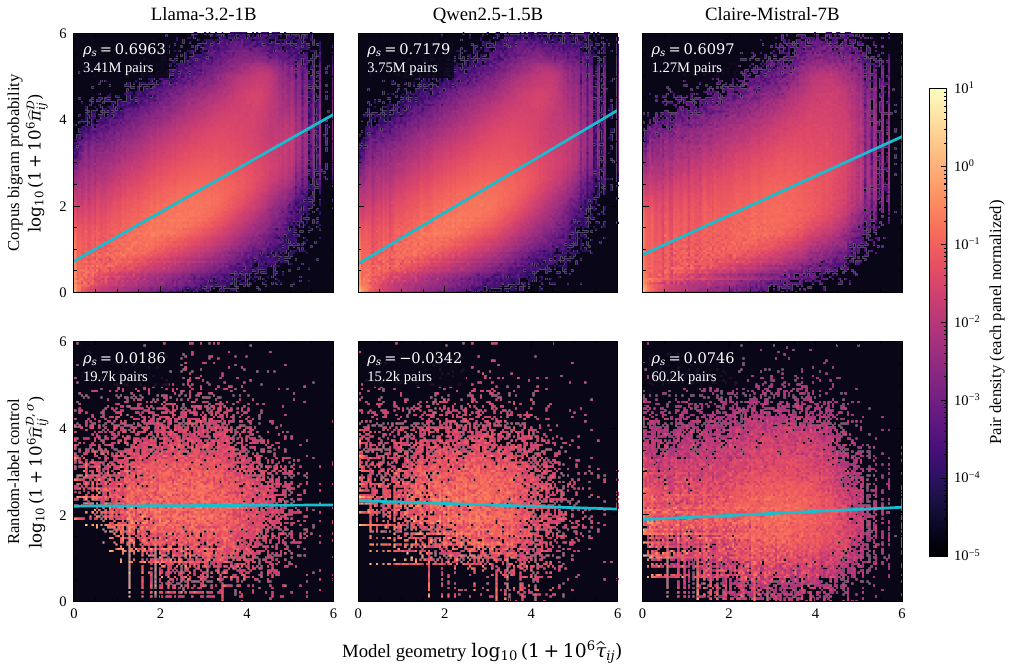}
\caption{\textbf{The alignment disappears when tokens are relabeled at random.} Corpus bigram probability against the model geometry under the Gaussian law, with the true labels $\widehat\pi^{\mathcal D}$ (top) and after the random relabeling $\widehat\pi^{\mathcal D,\sigma}$ (bottom). Cyan lines are least-squares fits.}
\label{fig:ta_random}
\end{figure}

We plot in Figure~\ref{fig:ta_random} the previous Figure~\ref{fig:english_corpus_affinity} with the added random relabeling baseline.

\subsection{Controlling for token frequency}
\label{sapp:ta_pairs}

Frequent tokens have high scores in both geometries, which could explain part of the high transition affinity. We check that the two geometries still agree when we only compare tokens of similar frequency.

\textbf{Tetrads.} We rank tokens by frequency, as sources and as successors, and cut each ranking into blocks of 16 consecutive tokens. A \emph{tetrad} consists of two sources $i,i'$ from the same block and two successors $j,j'$ from the same block, such that all four pairs are in $\mathcal P^+_{\mathcal T,\mathcal D}$. We ask whether $i$ favors $j$ over $j'$ more than $i'$ does. For $x=\log\widehat\tau^{M}$ (model) or $x=\log\widehat\pi^{\mathcal D}$ (corpus), the answer is the sign of
\begin{equation}
 D_x=(x_{ij}-x_{ij'})-(x_{i'j}-x_{i'j'}).
 \label{eq:tetrad}
\end{equation}
We call \emph{tetrad concordance} the fraction of tetrads in which $D_\tau$ and $D_\pi$ have the same sign, computed on 2M random tetrads and discarding ties. It is $1$ if the model and the corpus always agree, and $0.5$ if they agree no more than by chance.

\textbf{What this controls for.} The most natural effect of frequency is multiplicative: a successor $j$ that is twice as frequent is twice as likely after every source. In the corpus, this is exactly what happens if successive tokens are independent, since $\widehat\pi^{\mathcal D}_{\mathbf t_i\rightarrow\mathbf t_j}$ is then close to the frequency of $j$. More generally, suppose that a score has the form $a_i\,b_j\,c_{ij}$, where $a_i$ depends only on the source, $b_j$ only on the successor, and $c_{ij}$ on the pair. Its logarithm is $\log a_i+\log b_j+\log c_{ij}$, so $a$ and $b$ cancel in $D_x$, and only the pair term $c$ remains. A concordance above $0.5$ then means that the model and the corpus share information on which tokens go together, beyond how frequent each token is. Frequency effects that are not multiplicative do not cancel. Comparing tokens of similar frequency already limits them, and we test them separately below.

\textbf{Null.} We compare the concordance with the random-label control of Appendix~\ref{sapp:ta_random}, except that $\sigma$ now only permutes tokens within blocks of 16 consecutive frequency ranks. This approximately preserves the frequencies but not the pairs, and gives a concordance of $0.500$.

\textbf{Results.} The concordance is $0.548$, $0.550$, and $0.551$, while none of 200 random relabelings exceeds $0.502$. The agreement beyond frequency is thus modest but clear. It stays above the null when we change the sampling law, and when we remove the pairs sampled only once ($41.7\%$, $40.6\%$, and $44.1\%$ of the pairs, Table~\ref{tab:ta_tetrads}).

\textbf{Non-multiplicative effects of frequency.} Two checks show that these effects do not explain the agreement (Table~\ref{tab:ta_tetrads}, bottom). First, any smooth effect of frequency becomes negligible in $D_x$ when the tokens have nearly the same frequency. Yet the concordance increases when we only keep the tetrads whose two sources, and whose two successors, differ in frequency by less than $2\%$. Second, we remove any joint effect $f(\mathrm{freq}_i,\mathrm{freq}_j)$ on $\log\widehat\tau^{M}$ and $\log\widehat\pi^{\mathcal D}$, whatever its form. We estimate $f$ by averaging each score over pairs of similar frequencies ($100\times100$ quantile cells), and subtract it. The concordance does not change.

\begin{table}[ht]
\centering
\small
\caption{\textbf{The two geometries agree beyond token frequency.} Tetrad concordance, under the Gaussian law unless stated otherwise. The null is $0.500$.}
\label{tab:ta_tetrads}
\begin{tabular}{lccc}
\toprule
 & Llama & Qwen & Claire \\
\midrule
All tetrads & \textbf{0.548} & \textbf{0.550} & \textbf{0.551} \\
\midrule
Box & 0.520 & 0.527 & 0.519 \\
$\Sigma$ computed on FineWeb~\citep{penedo2024fineweb} & 0.541 & 0.543 & 0.542 \\
Pairs sampled at least twice & 0.547 & 0.550 & 0.552 \\
\midrule
Frequencies differing by less than $10\%$ & 0.555 & 0.556 & 0.546 \\
Frequencies differing by less than $5\%$ & 0.556 & 0.556 & 0.549 \\
Frequencies differing by less than $2\%$ & 0.563 & 0.562 & 0.554 \\
Joint effect of both frequencies removed & 0.548 & 0.550 & 0.551 \\
\bottomrule
\end{tabular}
\end{table}

\textbf{The agreement is higher when the counts are less noisy.} Most tetrads involve small counts, which makes the signs of $D_\tau$ and $D_\pi$ noisy and pulls the concordance towards $0.5$. We measure how reliable each sign is by $z=|D_x|/\sqrt{\sum 1/n}$, where the sum runs over the four counts $n$ used to compute $D_x$, and the denominator estimates its standard deviation under Poisson noise. Table~\ref{tab:ta_evidence} groups tetrads by the smaller of their two $z$-scores. The concordance rises from $0.52$ for the noisiest tetrads to $0.61$--$0.63$ when both $z$-scores exceed 3. This holds for the three models above and for two Qwen3 models~\citep{yang2025qwen3}, which we discuss in Appendix~\ref{sapp:ta_tied}. Among these reliable tetrads, the concordance reaches $0.694$, $0.699$, and $0.638$ for Llama, Qwen, and Claire when frequencies also differ by less than $2\%$. We do not expect it to reach $1$, since the model learns more than bigrams.

\begin{table}[ht]
\centering
\small
\caption{\textbf{The agreement is higher when the counts are less noisy.} Tetrad concordance under the Gaussian law, by the smaller of the two $z$-scores. Last row: largest value over 100 random relabelings within frequency blocks (20 per model).}
\label{tab:ta_evidence}
\begin{tabular}{lccccc}
\toprule
Smaller $z$-score & $<1$ & $1$--$2$ & $2$--$3$ & $3$--$5$ & $\geq5$ \\
\midrule
Llama-3.2-1B & 0.517 & 0.561 & 0.598 & \textbf{0.620} & \textbf{0.614} \\
Qwen2.5-1.5B & 0.518 & 0.559 & 0.599 & \textbf{0.623} & \textbf{0.627} \\
Claire-Mistral-7B & 0.519 & 0.560 & 0.596 & \textbf{0.607} & \textbf{0.619} \\
Qwen3-1.7B & 0.517 & 0.558 & 0.592 & \textbf{0.613} & \textbf{0.618} \\
Qwen3-8B & 0.517 & 0.557 & 0.593 & \textbf{0.615} & \textbf{0.617} \\
\midrule
Share of tetrads & 49--55\% & 23--24\% & 9--10\% & 5--8\% & 4--7\% \\
Null (largest value) & 0.502 & 0.503 & 0.505 & 0.507 & 0.507 \\
\bottomrule
\end{tabular}
\end{table}

\textbf{Matched candidates.} A simpler comparison leads to the same conclusion. We take one source $i$ and two candidates $j,j'$ within 16 frequency ranks of each other, and predict that the one with the larger $\widehat\tau^{M}$ follows $i$ more often in the corpus. This is correct in $58.4\%$, $58.8\%$, and $58.5\%$ of cases, against $51.3\%$, $50.2\%$, and $51.0\%$ when we choose the more frequent candidate instead.

\subsection{Comparison with cosine similarity}
\label{sapp:ta_tied}

We read the model geometry exclusively from the rows of the unembedding matrix. The standard way to compare such vectors is their cosine similarity. It has been used to find related words~\citep{word2vec}, to study how output embeddings concentrate in a narrow cone during training~\citep{gao2018representation}, and more generally to measure semantic similarity~\citep{steck2024cosine}. We check that $\widehat\tau^{M}$ captures something different.

\textbf{What differs.} Cosine similarity compares two vectors in isolation, and is symmetric. In contrast, $\widehat\tau^{M}_{\mathbf t_i\rightarrow\mathbf t_j}$ measures how often $j$ is the runner-up when $i$ has the highest logit. It thus depends on all the other tokens, and on the direction of the pair. Cosine similarity also depends on the choice of coordinates~\citep{park2024the}: for any invertible matrix $A$, replacing $\mathbf h$ by $A^{-1}\mathbf h$ and $\mathbf e_i$ by $A^{\top}\mathbf e_i$ leaves every logit unchanged, but changes the cosines. Under the Gaussian law, $\widehat\tau^{M}$ depends only on the distribution of the logits, so it does not change.

\begin{table}[ht]
\centering
\small
\caption{\textbf{$\widehat\tau^{M}$ captures information that cosine similarity misses.} Comparison of both quantities with the corpus, under the Gaussian law. Matched candidates are defined in Appendix~\ref{sapp:ta_pairs}.}
\label{tab:ta_cosine}
\begin{tabular}{lccccc}
\toprule
 & Llama & Qwen & Claire & Qwen3-1.7B & Qwen3-8B \\
Embeddings & tied & tied & untied & tied & untied \\
\midrule
\multicolumn{6}{l}{\emph{Tetrad concordance}} \\
\quad $\widehat\tau^{M}$ & 0.548 & 0.550 & 0.551 & 0.544 & 0.543 \\
\quad Cosine & 0.547 & 0.518 & 0.527 & 0.513 & 0.514 \\
\midrule
\multicolumn{6}{l}{\emph{Partial correlation with the corpus}} \\
\quad $\widehat\tau^{M}$ given the cosine & 0.087 & 0.138 & 0.125 & 0.124 & 0.120 \\
\quad Cosine given $\widehat\tau^{M}$ & 0.060 & 0.001 & $-$0.013 & 0.002 & 0.003 \\
\midrule
\multicolumn{6}{l}{\emph{Matched candidates}} \\
\quad $\widehat\tau^{M}$ & 58.4\% & 58.8\% & 58.5\% & 57.7\% & 57.9\% \\
\quad Cosine & 54.1\% & 51.6\% & 51.5\% & 51.6\% & 51.7\% \\
\bottomrule
\end{tabular}
\end{table}

\textbf{$\widehat\tau^{M}$ agrees more with the corpus.} We compute the tetrad concordance of Appendix~\ref{sapp:ta_pairs} with $x_{ij}=\cos(\mathbf e_i,\mathbf e_j)$ instead of $\log\widehat\tau^{M}$, on the same tetrads. It is only $0.518$ for Qwen and $0.527$ for Claire, against $0.550$ and $0.551$ for $\widehat\tau^{M}$ (Table~\ref{tab:ta_cosine}). We also compute the partial correlation between $D_\tau$ and $D_\pi$ given $D_{\cos}$, which measures what $\widehat\tau^{M}$ tells us about the corpus once the cosine is known. It is positive in all five models. Conversely, the cosine adds almost nothing once $\widehat\tau^{M}$ is known, in the two Qwen3 models where we measured it.

\textbf{Tied embeddings.} The cosine could matter most when input and output embeddings are tied. The residual stream then carries $\mathbf e_i$ to the last layer, so learning that $j$ follows $i$ could simply pull $\mathbf e_j$ towards $\mathbf e_i$. The alignment does not rely on this. Qwen3-1.7B (tied) and Qwen3-8B (untied)~\citep{yang2025qwen3} share a tokenizer, and thus the same corpus counts, and their results are nearly identical.

\section{Additional Distillation Experiments}
\label{app:distillation}

We first provide the full details for Table~\ref{tab:gpt} in Table~\ref{tab:gpt-full}. The four unrelated models are
\begin{itemize}
    \item DarwinAnim8or/gpt2-124M-tinystories\footnote{https://huggingface.co/DarwinAnim8or/gpt2-124M-tinystories},
    \item UDACA/gpt2-117M-2.2B-PubMedAbs\footnote{https://huggingface.co/UDACA/gpt2-117M-2.2B-PubMedAbs},
    \item UDACA/gpt2-117M-2.2B-USPTO\footnote{https://huggingface.co/UDACA/gpt2-117M-2.2B-USPTO},
    \item UDACA/gpt2-117M-2.2B-USPTOAndPubMedAbs\footnote{https://huggingface.co/UDACA/gpt2-117M-2.2B-USPTOAndPubMedAbs}.
\end{itemize}

\begin{table}[ht]
    \centering
    \small
    \setlength{\tabcolsep}{5pt}
    \caption{\textbf{The transition affinity between MiniLLM/teacher-gpt2-1.5B and 5 models of increasing relatedness does increase as expected.} The GPT-2 models increase in correlation with how much of the backbone model they learn from: gpt2 shares only its training data, init-gpt2-120M adds the same fine-tuning data, SeqKD-gpt2-120M trains on the backbone model's generated tokens, and KD-gpt2-120M trains on its full next-token distributions. The ordering holds when the 20 most frequent tokens are excluded. There is a clear distinction with the four unrelated models sharing the exact same architecture (first four rows).}
    \label{tab:gpt-full}
    \begin{tabular}{@{}l l c l c c@{}}
        \toprule
        & \multicolumn{3}{c}{Fine-tuning on Dolly} & \multicolumn{2}{c}{Spearman correlation} \\
        \cmidrule(lr){2-4} \cmidrule(l){5-6}
        Model & Initialization & Epochs & Target & All tokens & \textbf{Excl.\ top-20} \\
        \midrule
        DarwinAnim8or/gpt2-124M-tinystories& -- &--&-- &0.28 & \textbf{0.23} \\
        UDACA/gpt2-117M-2.2B-PubMedAbs& -- & --&--&0.43 & \textbf{0.41} \\
        UDACA/gpt2-117M-2.2B-USPTO& -- & -- & --     & 0.47 & \textbf{0.44} \\
        UDACA/gpt2-117M-2.2B-USPTO...& --   & -- & --                            & 0.46 & \textbf{0.44} \\
        gpt2                    & --   & -- & --                            & 0.52 & \textbf{0.49} \\
        MiniLLM/init-gpt2-120M  & gpt2 & 3  & Human tokens                  & 0.55 & \textbf{0.53} \\
        MiniLLM/SeqKD-gpt2-120M & gpt2 & 20 & Teacher tokens                & 0.58 & \textbf{0.56} \\
        MiniLLM/KD-gpt2-120M    & gpt2 & 20 & Teacher logits & 0.63 & \textbf{0.61} \\
        \bottomrule
    \end{tabular}
\end{table}

We also conduct additionnal experiments using Llama-3.1-8B~\citep{llama} as the reference model and comparing it with the seven models
in Table~\ref{tab:ta_model_lineage}. Llama-3.2-3B\footnote{https://huggingface.co/meta-llama/Llama-3.2-3B} is obtained from Llama-3.1-8B
by pruning and knowledge distillation, using logits from Llama-3.1-8B and
Llama-3.1-70B as token-level targets. Swallow~\citep{Fujii:COLM2024, Okazaki:COLM2024},
Tulu~3~\citep{lambert2024tulu3}, and Hermes~3~\citep{teknium2024hermes3technicalreport} are Llama-3.1-based variants obtained through continued
pre-training or post-training.
OLMo-2-0425-1B~\citep{olmo20242olmo2furious}, 
stable-code-3B~\citep{stable-code-3b}
, and 
Hunyuan-7B-Instruct~\footnote{https://huggingface.co/tencent/Hunyuan-7B-Instruct}
are unrelated models used for cross-family comparison.
As in Section~\ref{sec:transition_affinity}, we compare transition affinity over directed token pairs observed in both models. We report two settings: all eligible tokens, and
excluding the 20 most frequent tokens (whitespace, commas, periods, newlines,
and similar).

\begin{table}[ht]
    \centering
    \small
    \caption{\textbf{
    Llama-3.1-8B shares a greater transition affinity with models that are either distilled or fine-tuned from it.}
    Transition affinity is computed over corresponding token pairs observed in both models, without frequency filtering and after excluding the 20 most frequent tokens.}
    \setlength{\tabcolsep}{10pt}
    \begin{tabular}{lccc}
        \toprule
        Model & All tokens & \textbf{Excluding top-20 tokens} \\
        \midrule

        \multicolumn{3}{l}{\textit{Distilled or fine-tuned from Llama-3.1-8B}} \\
        Llama-3.2-3B        & 0.84 & \textbf{0.75} \\
        Swallow             & 0.83 & \textbf{0.78}  \\
        Tulu~3              & 0.80 & \textbf{0.75}  \\
        Hermes~3            & 0.85 & \textbf{0.81}  \\

        \midrule
        \multicolumn{3}{l}{\textit{Not distilled or fine-tuned from Llama-3.1-8B}} \\
        OLMo-2-0425-1B      & 0.78 & \textbf{0.59}  \\
        stable-code-3B      & 0.37 & \textbf{0.28}  \\
        Hunyuan-7B-Instruct & 0.74 & \textbf{0.62}  \\
        \bottomrule
    \end{tabular}
    \label{tab:ta_model_lineage}
\end{table}

\textbf{Results.}
With all tokens, the four Llama-related models have the highest correlations
with the reference (0.84 for Llama-3.2-3B, 0.83 for Swallow, 0.80 for Tulu~3,
0.85 for Hermes~3), but cross-family models also score high, notably
OLMo-2-0425-1B (0.78) and Hunyuan-7B-Instruct (0.74). Excluding the 20 most
frequent tokens, Llama-3.2-3B, Swallow, and Tulu~3 retain 0.75, 0.78, and 0.75,
while OLMo-2-0425-1B, stable-code-3B, and Hunyuan-7B-Instruct drop to 0.59,
0.28, and 0.62. Among the six models with results in both settings, the gap
between the lowest Llama-related score and the highest cross-family score grows
from 0.02 to 0.13. Filtering thus lowers absolute correlations but separates
the two groups clearly.

This is expected: a very frequent token shares large contact regions with almost every neighbor in every model, so it contributes structure shared across families rather than lineage-specific structure, consistent with the common punctuation and whitespace transitions in Section~\ref{sec:training_data}. Removing these tokens reduces this shared bias. Transition affinity therefore identifies models related by distillation and subsequent adaptation.

\end{document}